\documentclass[11pt]{article}
\usepackage[T1]{fontenc}
\usepackage[utf8]{inputenc}
\usepackage{lmodern,microtype}
\usepackage[letterpaper,margin=1in]{geometry}
\usepackage{amsmath,amssymb,amsthm,mathrsfs,mathtools,bm}
\usepackage{graphicx,booktabs,array,enumitem,xcolor}
\usepackage[round,authoryear]{natbib}
\usepackage{algorithm,algpseudocode,needspace}
\usepackage[hidelinks]{hyperref}
\usepackage[capitalize,noabbrev]{cleveref}
\usepackage[font=small,labelfont=bf]{caption}
\usepackage{fancyhdr}
\setlist{nosep,leftmargin=*}
\newtheorem{theorem}{Theorem}

\newtheorem{proposition}[theorem]{Proposition}

\theoremstyle{definition}
\theoremstyle{remark}
\theoremstyle{remark}\newtheorem*{remark*}{Remark}
\newcommand{\E}{\mathbb E}\newcommand{\Pp}{\mathbb P}
\newcommand{\1}{\mathbf 1}
\newcommand{\M}{\mathcal M}\newcommand{\NH}{\mathcal N_H}

\newcommand{\kl}{\operatorname{kl}}

\newcommand{\figpath}{figures/}

\newcommand{\proofstep}[2]{\par\medskip\noindent\textit{\underline{Step~#1: #2.}}\hspace{0.5em}\ignorespaces}
\allowdisplaybreaks[2]

\title{The Shape of Sample Complexity in Bayesian Best-Arm Identification}
\author{Alessio Russo\footnote{The work does not relate to the author's position at Amazon.}\\Amazon Robotics\\\texttt{russoals@amazon.com}
\and Aldo Pacchiano\\Boston University\\\texttt{pacchian@bu.edu}}
\date{December, 2026}
\begin{document}
\maketitle

\begin{abstract}
In this work we study Bayesian fixed-confidence best-arm identification. A bandit model is drawn from a known prior, and the learner wants to find its best arm with few samples, while keeping the error averaged over the prior below $\delta$. We show that the number of samples depends on how much prior mass lies close to where the best arm changes. For example, suppose that the prior density there is of order $\Delta^{\alpha-1}$ on both sides, where $\Delta$ is the gap between the means of the top two arms (for $\alpha=1$, this includes every density that is continuous and positive there). Then a learner whose error must be at most $\delta$ on every instance needs infinitely many samples on average when $\alpha\leq2$. However, a Bayesian learner can guess on the rare instances with a small gap, and its cost goes through three phases: it is of order $\delta^{1-2/\alpha}$ for $\alpha<2$, $\log^2(1/\delta)$ for $\alpha=2$, and $\log(1/\delta)$ for $\alpha>2$. More generally, we prove a lower bound that holds for every prior, and we give a simple elimination algorithm that attains these rates. The algorithm asks for less confidence as time passes, and it guesses once it reaches a budget that it calibrates to the prior.
\par\smallskip\noindent\emph{This is a preliminary version of an extended paper, which will give the complete proofs, their Lean formalization, the numerical methods, and further experiments.}
\end{abstract}

\section{Introduction}
In this work we study Bayesian fixed-confidence best-arm identification. In best-arm identification, a learner samples the arms of a bandit one at a time, and it must find the arm with the largest mean. In the fixed-confidence setting, the learner also chooses when to stop, and it must keep its probability of error at most a given level $\delta$ while using as few samples as possible.

The frequentist version of this problem, in which the error bound must hold at every bandit model, has been studied extensively in the bandit literature \citep{evendar2006,kaufmann2016,garivier2016,degenne2019,lattimore2020}. In contrast, the Bayesian version has attracted interest only recently \citep{jang2024,huang2026b}. In this version, the bandit model is drawn from a known prior, and the error averaged over the prior must be at most $\delta$. To fix ideas, consider two Gaussian arms whose means $\mu=(\mu_1,\mu_2)$ are drawn from a prior $H$. For independent Gaussian priors, \citet{jang2024} showed that the frequentist requirement makes the averaged number of samples infinite. Which property of the prior makes this number infinite?

\begin{figure}[t]
\centering
\includegraphics[width=\textwidth]{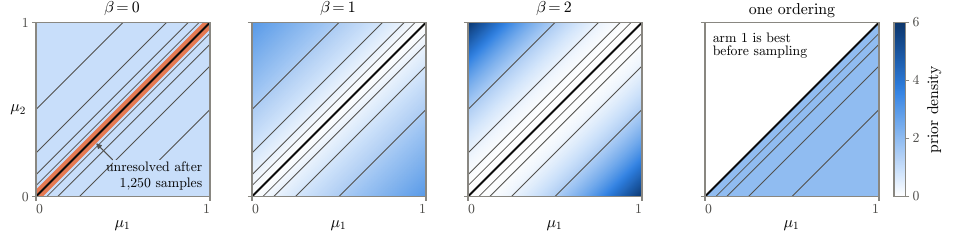}
\caption{The density $q_\beta$ of~\eqref{eq:qbeta} for $\beta=0,1,2$, with the boundaries $|\mu_1-\mu_2|=2^{-j}$ of the bands $B_j$. As an example, the orange strip $\{\Delta\le0.04\}$ marks the instances that $1{,}250$ samples per arm cannot resolve: with $\sigma=1$, the difference of the two empirical means then has standard deviation $0.04$. The last panel (density $2$ on $\{\mu_2<\mu_1\}$) has the gap law of $\beta=0$, but arm~1 is best before sampling.}
\label{fig:square}
\end{figure}

\begin{table}[b]
\centering\footnotesize
\caption{The three phases, when $F$ and $F_\wedge$ are between $c_0x^\alpha$ and $Cx^\alpha$ close to zero, for constants $c_0,C>0$ ($\NH$ is defined in~\eqref{eq:value} and $F_\wedge$ in \cref{sec:phases}). The frequentist complexity is the smallest averaged cost with error at most $\delta$ at every $\mu$ (\cref{prop:uniform}).}
\label{tab:phase}
\begin{tabular}{lll}
\toprule Phase & Bayesian complexity $\NH(\delta)$ & Frequentist complexity\\\midrule
$0<\alpha<2$ & $\Theta(\delta^{1-2/\alpha})$ & $\infty$\\
$\alpha=2$ & $\Theta(\log^2(1/\delta))$ & $\infty$\\
$\alpha>2$ & $\Theta(\log(1/\delta))$ & $\Theta(\log(1/\delta))$\\
\bottomrule
\end{tabular}
\end{table}
The answer lies close to the diagonal $\mu_1=\mu_2$, where the best arm changes (\cref{fig:square}). Any frequentist learner needs at least of order $\Delta^{-2}\log(1/\delta)$ samples at a parameter $\mu$ with gap $\Delta=|\mu_1-\mu_2|$ \citep{kaufmann2016}. Hence, the averaged cost depends on how much prior mass lies close to the diagonal. We write $F(x)=H(\Delta\le x)$ for this mass, and we assume that $F(x)\sim Cx^\alpha$ as $x\to0$. Then we group the parameters into the bands $B_j=\{\mu:2^{-j-1}<\Delta\le2^{-j}\}$, for $j\geq0$. The band $B_j$ has prior mass of order $C2^{-\alpha j}$, and each $\mu$ in it costs at least of order $4^j\log(1/\delta)$. Therefore, up to a constant, the band $B_j$ adds at least
\begin{equation}
C\,2^{-\alpha j}\cdot4^j\log(1/\delta)=C\,2^{(2-\alpha)j}\log(1/\delta)
\label{eq:band}
\end{equation}
to the averaged number of samples. In words, when we halve the gap, the cost at $\mu$ is multiplied by four, while the mass of a band is divided by $2^\alpha$. When $\alpha\leq2$ these contributions do not decrease, and the averaged cost is infinite. When $\alpha>2$ they are summable, and the bound is of order $\log(1/\delta)$. An independent Gaussian prior has $\alpha=1$, since its density is positive on the diagonal. This explains the result of \citet{jang2024} recalled above.

This infinite cost comes from asking for the same guarantee at every $\mu$. However, a Bayesian learner does not have this obligation. Since the error is averaged over the prior, the learner can accept a larger error on the rare parameters close to the diagonal, and use its samples for the others. This raises the question of this paper: how does the geometry of the prior close to where the best arm changes determine the number of samples that a Bayesian learner needs? We write $\NH(\delta)$ for this number: the smallest averaged number of samples of a learner whose averaged error is at most $\delta$.

Our main result gives the order of $\NH(\delta)$ under one more condition. Its lower bound needs a local symmetry close to the set $\{\Delta=0\}$, up to constants. Namely, if the prior has a density $q$, then for small $x$
\begin{equation}
\int_{\{\Delta(\mu)\leq x\}}\min\{q(\mu),q(\pi(\mu))\}\,d\mu\geq c_0x^\alpha,
\label{eq:intro-symmetry}
\end{equation}
where $\pi(\mu)$ is $\mu$ with the means of its top two arms swapped and $c_0>0$. The left side is the prior probability of a gap at most $x$, computed with the smaller of the densities at $\mu$ and at $\pi(\mu)$. Hence it is of order $x^\alpha$ when the prior puts comparable mass on both sides of $\{\Delta=0\}$. In words, in a neighborhood of $\{\Delta=0\}$ the geometry of the prior is similar whichever of the two best arms is the best, so that the prior cannot determine which one it is. This condition is mild. For example, it holds for every density of the form $\Delta^{\alpha-1}h(\mu)$ close to $\{\Delta=0\}$, with $h$ continuous and positive (\cref{sec:three-phases}). With $\alpha=1$, this includes every continuous and positive density, such as the Gaussian priors of the literature. Under these two conditions, $\alpha$ selects one of three phases for $\NH(\delta)$ (\cref{tab:phase}):
\begin{equation}
\NH(\delta)\asymp
\begin{cases}
\delta^{1-2/\alpha}, & 0<\alpha<2,\\
\log^2(1/\delta), & \alpha=2,\\
\log(1/\delta), & \alpha>2.
\end{cases}
\label{eq:rates}
\end{equation}
For $\alpha>2$ a frequentist learner has the same rate, while for $\alpha\leq2$ its averaged cost is infinite (\cref{prop:uniform}).

\paragraph{Contributions and related work.}
We make three contributions. First, we prove a lower bound for every prior (\cref{thm:profile}). In this bound, the learner splits one error budget across the gaps. In the optimal split, the learner guesses on the gaps below a critical gap. Above the critical gap, the accepted error decreases like the inverse square of the gap. Secondly, we show that this bound gives the three phases (\cref{thm:phases}).

Lastly, we give a simple elimination algorithm that attains the three rates (\cref{thm:pase}). The algorithm asks for less confidence as time passes, and it guesses once it reaches a budget that it calibrates to the prior. The three theorems hold for $K$ arms, dependent priors and exponential-family rewards. The appendices outline all proofs.

We now discuss related work. The scalar version of this problem is classical: it tests whether a scalar parameter $\theta$ lies above or below a boundary $\theta_0$. For one-parameter exponential families, \citet{bickelyahav1972} found the first-order Bayes risk of this sequential test for a prior density that is positive and continuous at $\theta_0$. For the same families, \citet{lai1997} treated prior densities that behave like $|\theta-\theta_0|^{\alpha-1}$ close to $\theta_0$, and gave the first-order Bayes risk for $\alpha\neq2$ when each sample has a cost. \citet[Sec.~3]{lai1997} also notes that a test with error at most $\delta$ at every $\theta$ has an infinite averaged cost for $\alpha<2$. However, these works test the sign of one parameter, so the learner has no arms to choose.

In best-arm identification, \citet{jang2024} introduced the Bayesian criterion and the coefficient $L(H)$, which is the density of the gap $\Delta$ at zero for independent priors. They proved a lower bound of order $L(H)^2/\delta$ for Gaussian rewards and independent Gaussian priors (which have $\alpha=1$). They matched this bound up to a factor $(\sigma_{\max}/\sigma_{\min})^2\log(L(H)/\delta)$, where $\sigma_{\max}$ and $\sigma_{\min}$ are the largest and the smallest standard deviations of the rewards.\footnote{We developed this work independently of the two papers of Huang, Hou and Tan. In fixed confidence, \citet{huang2026b} remove the factor $\log(L(H)/\delta)$, up to constants, for independent Gaussian priors with a common variance and unit-variance Gaussian rewards. They also allow abstention. Their algorithm screens the arms in stages (each with its own error allowance) down to a threshold set by a prior quantile. Then it runs a confirmation batch, and it may abstain. In contrast, our algorithm, prior-calibrated elimination (PCE, \cref{alg:main}), always recommends an arm. It has a single elimination threshold, which decreases with the number of samples and reaches zero at a budget calibrated to the prior. \citet{huang2026a} study the fixed-budget setting with abstention, for product priors. They use the prior density where the best arm is not unique, and a reduction to a sign problem for Gaussian rewards.} Hence, in best-arm identification, these works leave open the cost when $\alpha\neq1$, for dependent priors and for exponential-family rewards, and they give no lower bound for every prior. Our results cover these cases, up to constants.

Learned approaches also average over a prior: they meta-train a learner on tasks drawn from a prior, for pure exploration with finitely many hypotheses \citep{russo2026}, with continuous recommendations \citep{russo2026c} and with several agents \citep{hu2026}. Hence, this work is of interest for methods such as ICPE \citep{russo2026}, which learn exploration strategies in practice with a sequential architecture and a Bayesian objective.

\section{Setting and a running example}\label{sec:setting}
We consider $K\geq2$ arms, whose rewards come from a common regular one-parameter exponential family. The means lie in a compact interval $\M$, and $V(u)$ is the variance of the rewards at mean $u$. We fix known constants $v_-$ and $v_+$ with $0<v_-\leq V\leq v_+$ on $\M$, for example the minimum and the maximum of $V$ on $\M$, which exist since $V$ is continuous and positive on this compact interval. Gaussian rewards with variance $\sigma^2$ have $V=\sigma^2$, and then we take $v_-=v_+=\sigma^2$. The vector of means $\mu$ is drawn once from a prior $H$ on $\M^K$, and the best arm is unique almost surely. We write $d(u,v)$ for the KL divergence between the reward laws with means $u$ and $v$. A learner has a sampling rule, a stopping time $\tau$ and a recommendation $\widehat a$. We write $a^\star(\mu)$ for the best arm, $\Delta=\mu_{(1)}-\mu_{(2)}$ for the gap between the largest mean $\mu_{(1)}$ and the second-largest mean $\mu_{(2)}$, and $F(x)=H(\Delta\le x)$ for the gap law. We define
\begin{equation}
e(\mu)=\Pp_\mu(\widehat a\ne a^\star(\mu)),\qquad
p_H=\int e\,dH,\qquad
\NH(\delta)=\inf\bigl\{\E_H\tau:\ p_H\leq\delta\bigr\},
\label{eq:value}
\end{equation}
which are the error at $\mu$, the error averaged over the prior, and the smallest averaged number of samples of a Bayesian $\delta$-correct learner (a learner with $p_H\leq\delta$).

\paragraph{Uniform correctness.}
A learner is uniformly $\delta$-correct (or frequentist) when $e(\mu)\leq\delta$ at every $\mu\in\M^K$ with a unique best arm, also outside the support of $H$. The next result makes the band calculation of the introduction exact, and it extends the observation of \citet{jang2024} from Gaussian priors to general priors. Here $d_\M$ is the length of $\M$, and $\kl(p,p')$ is the KL divergence between Bernoulli laws with means $p$ and $p'$.
\begin{proposition}[Uniform correctness]\label{prop:uniform}
For $0<\delta<1/2$, every uniformly $\delta$-correct learner satisfies, with infinite values allowed,
\begin{equation}
\E_H\tau\geq2v_-\kl(1-\delta,\delta)\,\E_H\Delta^{-2},\qquad
\E_H\Delta^{-2}=d_\M^{-2}+2\int_0^{d_\M}F(x)x^{-3}\,dx.
\label{eq:uniform}
\end{equation}
If $\E_H[\Delta^{-2}\log\log(e^e+d_\M/\Delta)]<\infty$, there exists a uniformly $\delta$-correct learner with $\E_H\tau=O_H(\log(1/\delta))$, which we construct in \cref{app:uniform}.
\end{proposition}
Hence, when $F(x)\asymp x^\alpha$, a uniformly $\delta$-correct learner has a finite averaged cost exactly when $\alpha>2$, which gives the frequentist complexity in \cref{tab:phase}. The proof of the lower bound compares each $\mu$ with the instance where the means of its top two arms are swapped, at which the error is also at most $\delta$. Then it integrates the resulting bound $2v_-\kl(1-\delta,\delta)/\Delta^2$ over the prior (\cref{app:uniform}).

\begin{figure}[ht]
\centering
\includegraphics[width=\textwidth]{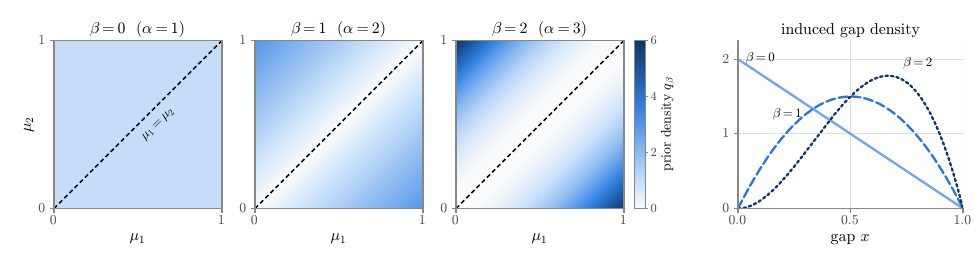}
\caption{The prior density $q_\beta$ of the running example~\eqref{eq:qbeta} over $\mu=(\mu_1,\mu_2)\in[0,1]^2$, for $\beta=0,1,2$, and the density $(\beta+1)(\beta+2)x^\beta(1-x)$ of the gap $\Delta=|\mu_1-\mu_2|$ that it induces. The dashed diagonal is the set where the best arm changes. As $\beta$ grows, the prior mass moves away from it, and $\alpha=\beta+1$ goes through the three phases.}
\label{fig:running}
\end{figure}

\paragraph{Running example.}
We illustrate the results with one family of priors, in which increasing a single parameter $\beta$ moves the prior mass away from the diagonal and takes $\alpha$ through the three phases. We take two Gaussian arms with noise $\sigma$, and the prior density $q_\beta$ with the gap law $F_\beta$, given by
\begin{equation}
q_\beta(\mu)=\tfrac{(\beta+1)(\beta+2)}{2}|\mu_1-\mu_2|^\beta\ \text{ on }[0,1]^2,\qquad
F_\beta(x)=(\beta+2)x^{\beta+1}-(\beta+1)x^{\beta+2},
\label{eq:qbeta}
\end{equation}
so that $\alpha=\beta+1$. Indeed, under $q_\beta$ the gap $\Delta=|\mu_1-\mu_2|$ has the density $(\beta+1)(\beta+2)x^\beta(1-x)$ on $(0,1)$, whose integral is $F_\beta$. When $\beta$ goes from $0$ to $2$, the prior mass only moves away from the diagonal (\cref{fig:running}). However, the Bayesian cost goes through all three phases (\cref{tab:phase}). At $\beta=0$ the density is positive on the diagonal, and the cost is of order $1/\delta$. At $\beta=1$ the density vanishes linearly, which gives the critical value $\alpha=2$. At $\beta=2$ the density vanishes quadratically, and the Bayesian and the frequentist costs are both of order $\log(1/\delta)$.

\section{Lower bounds and three phases}\label{sec:phases}
In this section we derive a lower bound for every prior (\cref{sec:lower-bound}), and we show that it gives the three phases (\cref{sec:three-phases}). The gap law is not enough for such a bound. For example, the uniform prior on $[0,1]^2$ (the square) and the density $2\,\1\{\mu_2<\mu_1\}$ (the triangle) have the same gap law. However, under the triangle, arm~1 is best before sampling (\cref{fig:square}), so recommending it costs nothing.

\subsection{The error-allocation lower bound}\label{sec:lower-bound}
This subsection derives the lower bound for every prior (\cref{thm:profile}), and it computes the optimal allocation of the error that defines it.

\paragraph{Swapped instances.}
A learner makes an error at $\mu$ when its data cannot distinguish $\mu$ from an instance with a different best arm. The simplest such instance is $\pi(\mu)$, which is $\mu$ with the means of its top two arms swapped. The swap $\pi$ is defined on the set $U$ of parameters whose two largest means are unique, and we write $H_U$ for the restriction of $H$ to $U$. A lower bound can use this comparison only where the prior gives mass to both $\mu$ and $\pi(\mu)$. Hence, we keep the shared mass $H_\wedge=H_U\wedge\pi_\#H_U$, which is the largest measure below both $H_U$ and its swapped version $\pi_\#H_U$. When $H$ has a density $q$, the shared mass has the density $\min\{q(\mu),q(\pi(\mu))\}$, so at each $\mu$ it keeps the part of the density that is also present at the swapped instance. We write $F_\wedge(x)=H_\wedge(0<\Delta\leq x)$ for the gap law of the shared mass, and \cref{tab:shared} gives $F_\wedge$ for three priors on $[0,1]^2$.

\begin{table}[t]
\centering\footnotesize
\caption{The shared mass $H_\wedge$ and its gap law $F_\wedge$ (\cref{sec:phases}) for three priors on $[0,1]^2$, with $0\leq x\leq1$. The running example $q_\beta$ and its gap law $F_\beta$ are given in~\eqref{eq:qbeta}.}
\label{tab:shared}
\begin{tabular}{llll}
\toprule Prior & density of $H_\wedge$ & $F(x)$ & $F_\wedge(x)$\\\midrule
Uniform square, $q=1$ & $1$ & $2x-x^2$ & $2x-x^2$\\
Triangle, $q=2$ on $\{\mu_2<\mu_1\}$ & $0$ & $2x-x^2$ & $0$\\
Running example $q_\beta$ & $q_\beta$ & $F_\beta$ & $F_\beta$\\
\bottomrule
\end{tabular}
\end{table}

\paragraph{The lower bound.}
We now state the lower bound, which integrates the comparison of $\mu$ with $\pi(\mu)$ against the shared mass. It measures this comparison by the information gap $z$ of $\mu$, given by $z^2/2=\max\{d(\mu_{(1)},\mu_{(2)}),d(\mu_{(2)},\mu_{(1)})\}$, so that $z=\Delta/\sigma$ for Gaussian rewards. We write $\nu_H$ for the law of $z$ under $H_\wedge$. Finally, we write $\ell(p)$ for the information needed to distinguish two instances with error $p$:
\[
\ell(p)=\kl(1-p,p)=(1-2p)\log\frac{1-p}{p}\quad\text{for }0<p\le\tfrac12,\qquad\ell(0)=+\infty,
\]
where $\kl$ is the Bernoulli KL divergence of \cref{sec:setting}.

\begin{theorem}[Error-allocation lower bound]\label{thm:profile}
Let $H$ be any prior. Then every Bayesian $\delta$-correct learner satisfies
\begin{equation}
\E_H\tau\geq\mathcal L_H(\delta)
:=\inf_\omega\Bigl\{2\int\frac{\ell(\omega(z))}{z^2}\,\nu_H(dz):\ 0\leq\omega\leq\tfrac12,\ \int\omega\,d\nu_H\leq\delta\Bigr\}.
\label{eq:profile}
\end{equation}
\end{theorem}
In words, $\omega(z)$ is the error that the learner accepts on instances with information gap $z$. The constraint is the error budget, and the bound charges $2\ell(\omega)/z^2$ samples to an instance with accepted error $\omega$. The proof extends the swapped-instance argument of \citet{jang2024}. Concretely, we apply the transportation lemma of \citet{kaufmann2016} to the pair $(\mu,\pi(\mu))$, we average the two resulting bounds by convexity, and we integrate against $H_\wedge$ (\cref{app:lower}).

\begin{figure}[b]
\centering
\begin{minipage}[c]{0.47\textwidth}
\includegraphics[width=\linewidth]{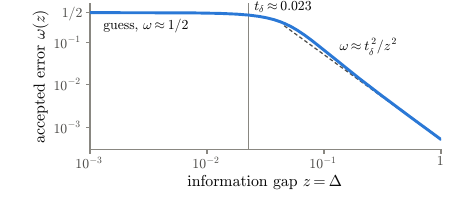}
\end{minipage}\hfill
\begin{minipage}[c]{0.5\textwidth}
\caption{The optimal allocation~\eqref{eq:allocation} against the information gap $z$, on logarithmic axes. As an example, we draw it for the running example with $\beta=1$, $\sigma=1$ (so that $z=\Delta$) and $\delta=0.01$, where the critical gap is $t_\delta\approx0.023$. The instances with a gap below $t_\delta$ carry $0.15\%$ of the prior mass, and on them the allocation accepts an error close to $1/2$, as a guess would. Above $t_\delta$, $\omega$ approaches $t_\delta^2/z^2$ (dashed). The curve depends only on $z/t_\delta$, so for another prior or another $\delta$ it only moves along the axis.}
\label{fig:allocation}
\end{minipage}
\end{figure}

\paragraph{The optimal allocation.}
The bound~\eqref{eq:profile} is a convex problem with one constraint, so we can solve it with one multiplier for the error budget. When $\delta<\nu_H((0,\infty))/2$, the optimal allocation (\cref{fig:allocation}) is
\begin{equation}
\omega(z)=\varphi\bigl(z^2/t_\delta^2\bigr),
\label{eq:allocation}
\end{equation}
where $\varphi$ is the inverse function of $-\ell'$ on $(0,1/2]$, and the critical gap $t_\delta$ is fixed by the error budget $\int\omega\,d\nu_H=\delta$. Equivalently, $-2\ell'(\omega(z))/z^2=2/t_\delta^2$ for every $z$. Since the bound charges $2\ell(\omega)/z^2$ samples to an instance with accepted error $\omega$, the left side is the number of samples saved per unit of extra error accepted at the gap $z$. Hence, at the optimum, this saving is the same on every gap, and it equals $2/t_\delta^2$. Otherwise, moving some error from a gap where it saves few samples to a gap where it saves many would keep the error budget and lower the bound. The function $\varphi$ decreases from $1/2$ at zero to zero at infinity, and $\varphi(y)\approx1/y$ for large $y$, since $-\ell'(p)\approx1/p$ for small $p$. Hence, the allocation has two regimes (\cref{fig:allocation}). Below $t_\delta$, the accepted error $\omega$ is close to $1/2$, as for a guess. The bound charges these instances little, since $\ell(\omega(z))\approx(z/t_\delta)^4/32$ for small $z$. Above $t_\delta$, the allocation accepts the error $\omega(z)\approx t_\delta^2/z^2$, so its confidence $\log(1/\omega(z))$ is about $\log(z^2/t_\delta^2)$. Since $\ell(p)\approx\log(1/p)$ for small $p$, the bound charges such an instance about $2z^{-2}\log(z^2/t_\delta^2)$ samples. In contrast, a uniformly $\delta$-correct learner must use the confidence $\log(1/\delta)$ on every gap.

\subsection{The three phases}\label{sec:three-phases}
We now show that the lower bound gives the three phases, first by a heuristic computation and then in a theorem (\cref{thm:phases}), whose conditions we discuss at the end.

\paragraph{Where the three phases come from.}
To see the three rates, we evaluate the bound for a polynomial prior. Concretely, take Gaussian rewards with $\sigma=1$ (so that $z=\Delta$), and assume that $F_\wedge(x)\approx F(x)\approx Cx^\alpha$ close to zero, with the gap density $\alpha Cx^{\alpha-1}$, as in the running example (\cref{app:lower} treats the general case). Then the critical gap $t_\delta$ (fixed by the error budget) is of order $\delta^{1/\alpha}$ for $\alpha<2$, and of order $\sqrt\delta$ up to a logarithm for $\alpha\geq2$. Moreover, the instances above $t_\delta$ give the order of the cost:
\begin{equation}
\int_{t_\delta}^{1}\frac{2\log(x^2/t_\delta^2)}{x^{2}}\,\alpha Cx^{\alpha-1}\,dx\ \asymp\
\begin{cases}
t_\delta^{\alpha-2}\asymp\delta^{1-2/\alpha}, & 0<\alpha<2,\\
\log^2(1/t_\delta)\asymp\log^2(1/\delta), & \alpha=2,\\
\log(1/t_\delta)\asymp\log(1/\delta), & \alpha>2.
\end{cases}
\label{eq:phases}
\end{equation}
For $\alpha<2$ the integrand, which behaves like $x^{\alpha-3}\log(x/t_\delta)$, puts its mass just above the critical gap. For $\alpha=2$ every scale between $t_\delta$ and $1$ contributes, which gives a squared logarithm. For $\alpha>2$ the large gaps dominate, and on these gaps the learner pays the frequentist price $\log(1/\delta)$. A uniformly $\delta$-correct learner pays the same integral with $t_\delta=0$ and with $\log(1/\delta)$ in place of $\log(x^2/t_\delta^2)$, which is infinite exactly when $\alpha\leq2$. The next result makes this heuristic exact.

\begin{theorem}[Three phases]\label{thm:phases}
Suppose that the gap law $F_\wedge$ of the mass that $H$ shares with its swapped version satisfies $F_\wedge(x)\geq c_0x^\alpha$ for some $c_0>0$ and all small $x>0$, and that $F(x)\leq Cx^\alpha$ for all $x>0$. Then $\NH(\delta)\asymp r_\alpha(\delta)$ as $\delta\to0$, where $r_\alpha(\delta)$ is $\delta^{1-2/\alpha}$ for $0<\alpha<2$, $\log^2(1/\delta)$ for $\alpha=2$, and $\log(1/\delta)$ for $\alpha>2$.
\end{theorem}
The lower bound of the three phases (\cref{thm:phases}) comes from the error-allocation bound (\cref{thm:profile}). Indeed, under the condition on $F_\wedge$, the bound $\mathcal L_H(\delta)$ is of order $r_\alpha(\delta)$, as the heuristic~\eqref{eq:phases} suggests, and \cref{app:lower} proves this with explicit constants. In the running example, $\beta=1$ gives $\mathcal L_H(\delta)\sim3\sigma^2\log^2(1/\delta)$. The upper bound comes from the algorithm of \cref{sec:algorithm}. The condition on $F_\wedge$ is needed only for the lower bound.

\paragraph{The geometry close to the ties.}
Since $F_\wedge\leq F$, the condition $F_\wedge(x)\geq c_0x^\alpha$ and the envelope $F(x)\leq Cx^\alpha$ together say that $F_\wedge$ and $F$ are both of order $x^\alpha$ close to zero. In words, close to the set $\{\Delta=0\}$ the geometry of the prior is similar whichever of the two best arms is the best, so that the prior cannot determine which one it is. This condition is mild: it holds as soon as, close to the ties, the densities at $\mu$ and at $\pi(\mu)$ have the same order. For example, suppose that close to $\{\Delta=0\}$ the density has the form $q(\mu)=\Delta^{\alpha-1}h(\mu)$, where $h$ extends continuously to this set from each side and is positive on it. Then, since $\Delta$ does not change under the swap, $\min\{q(\mu),q(\pi(\mu))\}=\Delta^{\alpha-1}\min\{h(\mu),h(\pi(\mu))\}$. Hence $F_\wedge(x)\geq c_0x^\alpha$ for small $x$. If the two one-sided limits of $h$ agree, as for a continuous $h$, we even have $F_\wedge(x)/F(x)\to1$. With $\alpha=1$, this covers every density that is continuous and positive where the best arm changes, such as the Gaussian priors of \citet{jang2024} and \citet{huang2026b}. More generally, we expect the phase to be set by the transverse profile of the density, that is, by how it decays as $\mu$ moves away from the ties. For instance, a density that is smooth across the ties and vanishes there to a finite order should give an odd $\alpha$, hence only the rates $1/\delta$ and $\log(1/\delta)$, and an exponent that varies along the ties should give the rate of its smallest value, up to logarithmic factors when this smallest value is a nondegenerate minimum at which the density keeps a positive coefficient (extended version).

The comparability of $F_\wedge$ with $F$ fails only when the prior is lopsided at the ties, and then the lower bound of \cref{thm:phases} can fail. For example, one side may be empty, as for the triangle, and then the prior already knows the best arm. The two sides may also thin out at different rates, such as $\Delta^{\beta_1}$ and $\Delta^{\beta_2}$ with $\beta_1<\beta_2$, and then $F_\wedge$ has a larger exponent than $F$.\footnote{We study this case in more detail in the extended version.} For the square and for the running example the density is symmetric, so $F_\wedge=F$ (\cref{tab:shared}). In contrast, the triangle has $F_\wedge=0$, which matches its zero cost.

\begin{remark*}[The envelope]
The envelope $F(x)\leq Cx^\alpha$ for all $x>0$ is the second condition of the three phases (\cref{thm:phases}). This condition is mild. Indeed, since $F\leq1$, a bound $F(x)\leq C_1x^\alpha$ that holds only for $x\leq x_0$ extends to every $x>0$ with $C=\max\{C_1,x_0^{-\alpha}\}$. For instance, the running example has $F_\beta(x)\leq(\beta+2)x^{\beta+1}$ by~\eqref{eq:qbeta}, so we can take $C=\beta+2$ and $\alpha=\beta+1$. The envelope excludes only the priors with more mass at small gaps than any multiple of $x^\alpha$, such as $F(x)\sim x^\alpha\log(1/x)$. For these priors, $\alpha$ is not the right exponent. The algorithm of \cref{sec:algorithm} can calibrate its budget from the envelope $(C,\alpha)$ alone.
\end{remark*}

\section{Prior-calibrated elimination}\label{sec:algorithm}
The lower bound suggests a simple principle: accept a small error on large gaps, and guess below the critical gap. However, the learner does not observe the gap of the instance. Intuitively, a comparison that is still open after many samples probably has a small gap. Hence, the learner can ask for less confidence as time passes, and guess once it reaches a budget set by the prior. PCE (\cref{alg:main}) implements this principle with a threshold that decreases with the number of samples and reaches zero at the budget. Moreover, it chooses the budget by computing its own error under the prior.

\subsection{The algorithm}
This subsection defines PCE: its checkpoints, its test, its threshold and the choice of its budget, which \cref{sec:budget} details.

\paragraph{Main quantities.}
For a fixed budget $\bar n$, PCE is a successive elimination. It samples the active arms equally, and it tests them only at a few sample sizes, the checkpoints. These are the distinct integers $\lceil r^k\rceil$ below $\bar n$, for $k\geq0$ and a ratio $r>1$, followed by $\bar n$ itself. We write them $n_0<\dots<n_m$, so that $m$ is the number of checkpoints before the budget and $n_m=\bar n$. With this geometric spacing, the algorithm runs only about $\log_r\bar n$ tests, so it has few chances to remove the best arm by mistake. Moreover, the algorithm still tests each comparison soon after the data can decide it.

At checkpoint $k$, the algorithm compares every active arm $i$ with the empirical leader $\widehat a$. It removes arm $i$ when its standardized deficit $D_i(n_k)$ is at least the threshold $b_k$, where
\begin{equation}
D_i(n)=\sqrt{\frac{n}{2v_+}}\,\bigl(\widehat g_{\widehat a}(n)-\widehat g_i(n)\bigr),\qquad
b_k^2=c\log\frac{\bar n}{n_k},
\label{eq:test}
\end{equation}
for a constant $c>0$. Here $\widehat g_i(n)$ is the empirical mean of arm $i$ after $n$ observations, projected on $\M$, and $v_+$ is the bound on the variance of the rewards of \cref{sec:setting}. For Gaussian rewards, $v_+=\sigma^2$ and the projection is not needed, so PCE can use the raw empirical means.

Finally, the budget is calibrated to the prior. We write $p_H(\bar n)$ for the prior error of PCE with budget $\bar n$ (its error averaged over the prior), and $\bar p(\bar n)$ for a computable upper bound on it. We search for the budget on the grid $\mathcal G=\{\lceil\rho^j\rceil:j\geq0\}$, for a ratio $\rho>1$. The budget $\bar n$ is the smallest element of $\mathcal G$ with $\bar p(\bar n)\leq\delta$. The geometric grid keeps this search short, since $\bar p$ is computed at only about $\log_\rho\bar n$ candidate budgets. \Cref{sec:budget} explains this choice and gives three choices of $\bar p$.

\begin{algorithm}[t]
\caption{$\mathrm{PCE}$: prior-calibrated elimination. The deficit $D_i$ and the threshold $b_k$ are defined in~\eqref{eq:test}, and the grid $\mathcal G$ and the error bound $\bar p$ just after it.}
\label{alg:main}
\begin{algorithmic}[1]
\Require prior $H$, target $\delta$, constant $c>0$, checkpoint ratio $r>1$, grid $\mathcal G$, error bound $\bar p$
\State $\bar n\gets\min\{n\in\mathcal G:\ \bar p(n)\leq\delta\}$
\State checkpoints $n_0<\dots<n_{m-1}$: the distinct integers $\lceil r^k\rceil<\bar n$, $k\geq0$, and $n_m=\bar n$
\State $\mathcal A\gets\{1,\dots,K\}$
\For{$k=0,1,\dots,m$}
\State sample every arm in $\mathcal A$ until it has $n_k$ observations
\State $\widehat a\gets$ empirical leader in $\mathcal A$ (ties broken at random); \textbf{if} $k=m$ \textbf{return} $\widehat a$
\State remove from $\mathcal A$ every arm $i$ with $D_i(n_k)\geq b_k$; \textbf{if} $|\mathcal A|=1$ \textbf{return} its arm
\EndFor
\end{algorithmic}
\end{algorithm}

\paragraph{The test and the threshold.}
The test $D_i(n_k)\geq b_k$ removes arm $i$ when it is behind the leader by at least $b_k\sqrt{2v_+/n_k}$. The squared threshold $b_k^2$ decreases from $c\log\bar n$ at the first checkpoint to zero at the budget, where PCE returns the empirical leader. The constant $c$ sets the confidence of each test: the test at checkpoint $k$ removes the best arm with probability at most $2(K-1)(n_k/\bar n)^\gamma$, where $\gamma=c/2$ for Gaussian rewards and $\gamma=c/4$ otherwise (\cref{app:pase}). We use $c=2$ for Gaussian rewards and $c=4$ otherwise, which give the three rates (\cref{thm:pase}).

The threshold mimics the optimal allocation of \cref{sec:lower-bound}, which accepts the error $\omega(z)\approx t_\delta^2/z^2$ on a gap $z$ far above the critical gap. PCE does not observe $z$, and it replaces the two gaps $z$ and $t_\delta$ by two sample sizes:
\begin{enumerate}
\item A comparison with gap $z$ ends after about $z^{-2}$ observations, up to a logarithm (\cref{app:pase}). Hence, the comparisons that end at checkpoint $k$ have $z^{-2}\approx n_k$.
\item The comparisons still open at the budget end with a guess, as the gaps below $t_\delta$ do in the optimal allocation, and both are calibrated to the same error budget $\delta$. Hence, the budget plays the role of the critical gap, and $\bar n$ is of order $t_\delta^{-2}$.
\end{enumerate}
Combining the two, the error that the test at checkpoint $k$ accepts is, up to the factor $2(K-1)$,
\[
\Bigl(\frac{n_k}{\bar n}\Bigr)^\gamma\approx\Bigl(\frac{z^{-2}}{t_\delta^{-2}}\Bigr)^\gamma=\Bigl(\frac{t_\delta^2}{z^2}\Bigr)^\gamma,
\]
which is the optimal error $\omega(z)$ when $\gamma=1$, as for our choices of $c$.

\subsection{Choosing the budget}\label{sec:budget}
We now discuss some strategies to choose the exploration budget $\bar n$. We set $\bar n=\min\{n\in\mathcal G:\ \bar p(n)\leq\delta\}$, where $\bar p\geq p_H$ is a computable bound on the prior error. We give three choices of $\bar p$, and \cref{thm:pase}, the upper bound, holds for each of them.

\paragraph{The exact prior error.}
For two arms with Gaussian rewards of variance $v_+$ and raw means, the prior error is
\begin{equation}
p_H(\bar n)=\int_0^\infty\bar e_2(x)\,F(dx),\qquad\bar e_2(x)=\Pp_x\bigl(S_{n_{\hat k}}<0\bigr).
\label{eq:exact}
\end{equation}
Here $S_n$ is the sum of the first $n$ differences between the rewards of the two arms,
\[
S_n=\sum_{l=1}^n\bigl(X_{1,l}-X_{2,l}\bigr),
\]
where $X_{a,l}$ is the $l$-th reward of arm $a$. The checkpoint $\hat k$ is the one at which PCE stops, that is, the first checkpoint $k$ with $|S_{n_k}|\geq b_k\sqrt{2v_+n_k}$. Finally, by symmetry we label the better arm as arm~1, so that $x=\mu_1-\mu_2$ is the gap, and $\Pp_x$ is the law of the walk at this gap: under $\Pp_x$, $S_n$ is a random walk with independent steps $N(x,2v_+)$.

\Cref{alg:exact} computes $\bar e_2(x)$ in two steps. First, it follows the walk from one checkpoint to the next, through the density $f_k$ of $S_{n_k}$ on the event that PCE has not stopped before checkpoint $k$. The walk continues only inside the band $(-h_k,h_k)$, where $h_k=b_k\sqrt{2v_+n_k}$. Then it adds up the probabilities that PCE stops on the wrong side, $S_{n_k}\leq-h_k$. With Gauss--Legendre nodes on each band $(-h_k,h_k)$, every integral is approximated by a finite sum, and the integrals over $(-\infty,-h_k)$ reduce to Gaussian tail probabilities. Finally, \eqref{eq:exact} gives $p_H(\bar n)$ by a one-dimensional quadrature over the gap. Then $\bar n$ is the smallest grid point with $p_H(\bar n)\leq\delta$. With $K\geq3$ arms, the error depends on all the means, so there is no such one-dimensional formula, and a simulation of the algorithm only estimates $p_H$.

\begin{algorithm}[ht]
\caption{Error $\bar e_2(x)$ of PCE at the gap $x$, for two Gaussian arms with raw means. Here $\phi_s$ is the density of $N(sx,2v_+s)$, the law of $s$ steps of the walk.}
\label{alg:exact}
\begin{algorithmic}[1]
\Require gap $x$, checkpoints $n_0<\dots<n_m=\bar n$, half-widths $h_k$
\State $f_0\gets\phi_{n_0}$
\For{$k=0,\dots,m-1$}
\State $f_{k+1}(y)\gets\int_{-h_k}^{h_k}f_k(u)\,\phi_{n_{k+1}-n_k}(y-u)\,du$ \Comment{the walk continues inside the band}
\EndFor
\State \Return $\bar e_2(x)=\sum_{k=0}^m\int_{-\infty}^{-h_k}f_k(y)\,dy$ \Comment{PCE stops on the wrong side}
\end{algorithmic}
\end{algorithm}

\paragraph{The explicit bound.}
When the exact error is not available, the budget can be selected with an explicit bound. For $K$ arms, every exponential family and every prior with $F(x)\leq Cx^\alpha$, the prior error is at most
\begin{equation}
P(\bar n)=2(K-1)\,C\,\Gamma(1+\alpha/2)\,(8v_+)^{\alpha/2}\Bigl[\sum_{k<m}\Bigl(\frac{n_k}{\bar n}\Bigr)^{\gamma}n_k^{-\alpha/2}+\bar n^{-\alpha/2}\Bigr],
\label{eq:explicit}
\end{equation}
where $\Gamma$ is the Gamma function, $\gamma=c/2$ for Gaussian rewards and $\gamma=c/4$ otherwise. The bound holds by a union bound over the checkpoints. At an instance with gap $\Delta$, checkpoint $k<m$ removes the best arm only if another arm is ahead of it by the margin $b_k\sqrt{2v_+/n_k}$. This event has probability at most $2(K-1)(n_k/\bar n)^\gamma e^{-n_k\Delta^2/(8v_+)}$. Similarly, the guess at the budget errs with probability at most $2(K-1)e^{-\bar n\Delta^2/(8v_+)}$ (\cref{app:pase}). Finally, the envelope gives $\E_He^{-n\Delta^2/(8v_+)}\leq C\,\Gamma(1+\alpha/2)(8v_+/n)^{\alpha/2}$ (\cref{app:pase}), and summing over the checkpoints gives $P$. Since $P$ is explicit, we evaluate it on the grid in increasing order, and $\bar n$ is the first grid point with $P(\bar n)\leq\delta$, which exists by the upper bound (\cref{thm:pase}). However, $P$ uses only the envelope, so it can be very conservative.

\paragraph{The pairwise bound.}
A tighter choice compares the best arm with each other arm separately. For $K$ arms, the prior error is also at most
\begin{equation}
P_2(\bar n)=\E_H\sum_{j\neq a^\star}e_2(\mu,j),
\label{eq:pairwise}
\end{equation}
where $e_2(\mu,j)$ is the error of PCE run on the best arm $a^\star$ and the arm $j$ alone, with the same budget and thresholds. The bound holds because the estimates of two arms that both survive checkpoint $k$ differ by less than the margin, so the run on these two arms alone does not stop at checkpoint $k$. Hence, when the algorithm removes the best arm, the run on the best arm and the leader removes it too, and the same holds for an error at the budget (\cref{app:pase}). Moreover, the bounds of the explicit case give $P_2\leq P$. For Gaussian rewards with a common variance and raw means, $e_2(\mu,j)=\bar e_2(\mu_{a^\star}-\mu_j)$, with $\bar e_2$ of~\eqref{eq:exact}, so that
\[
P_2(\bar n)=\sum_{i=2}^K\int_0^\infty\bar e_2(x)\,Q_i(dx),
\]
where $Q_i$ is the law of the gap $\mu_{(1)}-\mu_{(i)}$ between the largest and the $i$-th largest mean. Hence $P_2$ costs $K-1$ two-arm computations, and $\bar n$ is the smallest grid point with $P_2(\bar n)\leq\delta$. Calibrating with $P_2$ costs about as many samples as calibrating with the exact error (estimated by simulation), on independent priors with three and five arms (extended version).

With each choice, the prior error is at most $\bar p(\bar n)\leq\delta$, so PCE is Bayesian $\delta$-correct by construction, up to the numerical error of $\bar p$.

\subsection{Guarantees}
The next result shows that, with any of these choices of $\bar p$, suitable threshold constants give the optimal rate.

\begin{theorem}[Guarantees for $\mathrm{PCE}$]\label{thm:pase}
Assume that $F(x)\leq Cx^\alpha$ for all $x>0$, with $C>0$ and $\alpha>0$, and that $c>0$. Let $\gamma=c/2$ for Gaussian rewards, with raw or projected means, and $\gamma=c/4$ otherwise. Let $\bar p$ be any computable bound with $p_H(n)\leq\bar p(n)\leq P(n)$ for every budget $n$, such as the exact prior error, the pairwise bound $P_2$ or $P$ itself.
\begin{enumerate}[label=(\roman*)]
\item For every $\delta\in(0,1)$ the budget $\bar n$ exists, and \textup{PCE} is Bayesian $\delta$-correct.
\item If $\gamma>\alpha/2$ when $\alpha<2$, and $\gamma\geq1$ when $\alpha\geq2$, then $\E_H\tau\leq A\,r_\alpha(\delta)$ for all $\delta\leq\delta_0$, where $A$ and $\delta_0>0$ depend only on $C,\alpha,K,v_+,d_\M,c,r,\rho$. For two arms and $\alpha\geq2$, any $\gamma>0$ suffices.
\end{enumerate}
In particular, $c=2$ for Gaussian rewards and $c=4$ in general give the rate $r_\alpha(\delta)$ of the three phases (\cref{thm:phases}) for every $\alpha>0$ and every $K$.
\end{theorem}

\paragraph{Ideas of the proof.}
The proof has two steps (\cref{app:pase}). First, a union bound over the checkpoints gives $p_H\leq P$. Since $\bar p\leq P$, the calibrated budget is at most the smallest grid point with $P\leq\delta$, which is of order $(C/\delta)^{2/\alpha}$ when $\gamma>\alpha/2$ and at most polynomial in $1/\delta$ otherwise.\footnote{The condition $\gamma>\alpha/2$ for $\alpha<2$ is close to necessary: in the extended version we show that, for two Gaussian arms, a threshold constant $c<\alpha$ misses the rates by a polynomial factor.} Secondly, on an instance with gap $\Delta$, the algorithm stops after about $\log(\bar n\Delta^2)/\Delta^2$ observations per arm, and never after $\bar n$. Integrating this cost against the envelope gives a total of order $C\bar n^{1-\alpha/2}$ for $\alpha<2$, $\log^2\bar n$ for $\alpha=2$ and $\log\bar n$ for $\alpha>2$, as in~\eqref{eq:phases}. With $K\geq3$ arms, a wrong removal of the best arm can also leave the algorithm running until the budget, which costs at most $K\bar n\delta$. For $\alpha\geq2$ the cost depends on $\bar n$ only through $\log\bar n$, except for the term $K\bar n\delta$. The condition $\gamma\geq1$ keeps this term at most of order $\log(1/\delta)$. Hence, with the budget above, the cost has the order $r_\alpha(\delta)$.

\subsection{Numerical illustration}
We now compare PCE with the Screen-and-Confirm algorithm of \citet{huang2026b} on the running example.

\begin{figure}[t]
\centering
\includegraphics[width=\textwidth]{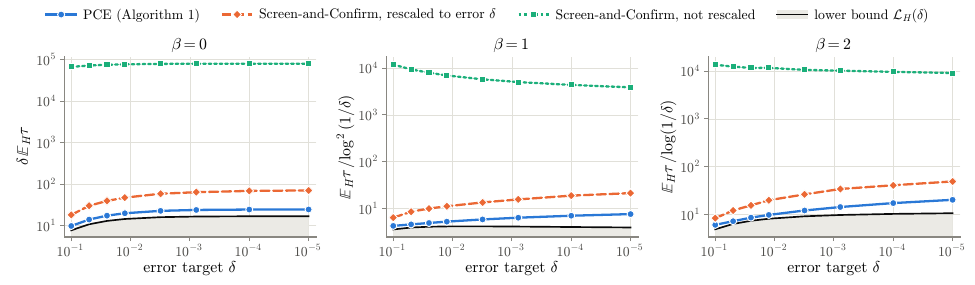}
\caption{Costs of PCE and of Screen-and-Confirm \citep{huang2026b} against the error target $\delta$, on the running example with $\sigma=1$. PCE and the rescaled Screen-and-Confirm are calibrated to $\delta$. The costs are normalized so that the rate $r_\alpha(\delta)$ of the three phases (\cref{thm:phases}) gives a flat curve: $\delta\,\E_H\tau$ for $\beta=0$, $\E_H\tau/\log^2(1/\delta)$ for $\beta=1$ and $\E_H\tau/\log(1/\delta)$ for $\beta=2$. The shading lies below the lower bound $\mathcal L_H(\delta)$ of \cref{thm:profile}. PCE uses $c=2$, $r=1.06$, the raw empirical means and the exact prior error. Screen-and-Confirm runs without abstention, either with its batches rescaled to the error target $\delta$ or with the constants of its proofs (not rescaled).}
\label{fig:simulation}
\end{figure}

\paragraph{Setup.}
The bandit model has two arms with Gaussian rewards of variance $\sigma^2=1$, so that $v_+=1$. As in the running example, the means $\mu=(\mu_1,\mu_2)$ are drawn from the prior $q_\beta(\mu)=\tfrac{(\beta+1)(\beta+2)}{2}|\mu_1-\mu_2|^\beta$ on $[0,1]^2$, for $\beta=0,1,2$, so that $\alpha=\beta+1$. On this model, \cref{fig:simulation} gives the costs of both algorithms, computed exactly by quadrature over the gap. Screen-and-Confirm is designed for abstention, while in our setting the learner must recommend an arm. Hence, we run it without abstention and without its confirmation batch.

\paragraph{Calibration.}
Screen-and-Confirm sets its batch sizes by the constants of its analysis, and with these constants it is much more careful than the target $\delta$ requires. Indeed, its prior error is $107$ to $106{,}000$ times smaller than $\delta$, and it costs $445$ to $6{,}900$ times as much as PCE (the dotted curves of \cref{fig:simulation}). Hence, we calibrate Screen-and-Confirm. We multiply all its batch sizes by a common factor, and we tune the target used in its design. Among these settings, we keep the cheapest one whose prior error is at most $\delta$ (extended version). This rescaling is ours, since \citet{huang2026b} do not tune these constants, and their guarantees are proved for the constants of their analysis. In contrast, for PCE the calibration is part of the method: its budget (\cref{sec:budget}) already brings the prior error close to $\delta$, and the upper bound (\cref{thm:pase}) holds with this budget. After calibration, the prior errors of both algorithms lie between $0.92\delta$ and $\delta$.

With more arms, this tuning can become costly. For independent uniform or normal means, the gap laws $Q_i$ of \cref{sec:budget} are known, and the pairwise bound $P_2$ calibrates PCE with the two-arm error curve and $K-1$ one-dimensional integrals for each budget. In contrast, the error of Screen-and-Confirm at $\mu$ depends on all $K$ means. Hence, at each setting that the tuning tries, its prior error is in general a $K$-dimensional integral. For example, a product grid needs a number of nodes exponential in $K$ for this integral, and a plain Monte Carlo average needs order $1/\delta$ draws from the prior to resolve an error of order $\delta$. More refined methods, such as importance sampling, may reduce this cost.

\paragraph{Results.}
With these calibrations, PCE is cheaper at every target, by a factor between $1.37$ and $2.87$. At $\delta=10^{-5}$, PCE costs $1.46$, $1.93$ and $1.90$ times the lower bound $\mathcal L_H(\delta)$ for $\beta=0,1,2$, and Screen-and-Confirm costs $2.87$, $2.81$ and $2.42$ times as much as PCE. For $\beta=0$ the normalized cost of PCE levels off for $\delta$ below $10^{-3}$, as the rate predicts. However, for $\beta=1$ and $\beta=2$ the normalized cost still grows at $\delta=10^{-5}$.

\section{Conclusions}\label{sec:conclusions}
We showed that the number of samples of Bayesian best-arm identification depends on how much prior mass lies close to where the best arm changes. \Cref{thm:profile} gives a lower bound for every prior. Moreover, the three phases (\cref{thm:phases}) hold for $K$ arms, dependent priors and exponential-family rewards: when $F$ and $F_\wedge$ both grow like $x^\alpha$, the exponent $\alpha$ selects one of the rates $\delta^{1-2/\alpha}$, $\log^2(1/\delta)$ and $\log(1/\delta)$. The condition on $F_\wedge$ says that, close to the set $\{\Delta=0\}$, the geometry of the prior is similar whichever of the two best arms is the best, so that the prior cannot determine which one it is. PCE attains these rates (\cref{thm:pase}). Moreover, when $F(x)\asymp x^\alpha$, a uniformly $\delta$-correct learner has a finite averaged cost exactly when $\alpha>2$ (\cref{prop:uniform}), which extends the observation of \citet{jang2024} to general priors.

We now discuss some directions for future work. First, we leave the exact first-order constants to a separate paper. A natural next step is to move from unstructured bandits to structured and contextual problems, in which one observation can be informative about several arms. This extension would cover the problems addressed by in-context pure exploration \citep{russo2026}, such as best-arm identification with hidden information, hypothesis testing in MDPs and search problems. It would also cover the extensions of in-context pure exploration to continuous recommendations \citep{russo2026c} and to several agents \citep{hu2026}. Finally, sharp constants for general priors, the sharp threshold constant for non-Gaussian rewards, abstention beyond independent Gaussian priors, and misspecified priors remain open.

\paragraph{AI assistance.}
An AI assistant was used to check proof arguments, write code and edit the text; the authors take full responsibility for all statements, proofs and code.

{\small\bibliographystyle{plainnat}
\bibliography{refs}}

@inproceedings{bickelyahav1972,
  author    = {Bickel, P. J. and Yahav, J. A.},
  title     = {On the {W}iener process approximation to {B}ayesian sequential testing problems},
  booktitle = {Proceedings of the Sixth Berkeley Symposium on Mathematical Statistics and Probability},
  volume    = {1},
  pages     = {57--84},
  publisher = {University of California Press},
  year      = {1972},
  doi       = {10.1525/9780520325883-006}
}

@article{cappe2013,
  author    = {Capp{\'e}, Olivier and Garivier, Aur{\'e}lien and Maillard, Odalric-Ambrym and Munos, R{\'e}mi and Stoltz, Gilles},
  title     = {{K}ullback--{L}eibler upper confidence bounds for optimal sequential allocation},
  journal   = {The Annals of Statistics},
  volume    = {41},
  number    = {3},
  pages     = {1516--1541},
  year      = {2013},
  doi       = {10.1214/13-AOS1119}
}

@inproceedings{garivier2016,
  author    = {Garivier, Aur{\'e}lien and Kaufmann, Emilie},
  title     = {Optimal Best Arm Identification with Fixed Confidence},
  booktitle = {29th Annual Conference on Learning Theory},
  series    = {Proceedings of Machine Learning Research},
  volume    = {49},
  pages     = {998--1027},
  year      = {2016},
  url       = {https://proceedings.mlr.press/v49/garivier16a.html}
}

@misc{huang2026a,
  author        = {Huang, Yuqi and Hou, Yunlong and Tan, Vincent Y. F.},
  title         = {{B}ayesian Best-Arm Identification with Abstention: A Polynomial-to-Exponential Phase Transition},
  howpublished  = {arXiv:2606.29203},
  year          = {2026},
  eprint        = {2606.29203},
  archivePrefix = {arXiv},
  primaryClass  = {cs.LG}
}

@misc{huang2026b,
  author        = {Huang, Yuqi and Hou, Yunlong and Tan, Vincent Y. F.},
  title         = {{B}ayesian Fixed-Confidence Best-Arm Identification with Abstention},
  howpublished  = {arXiv:2610.30384},
  year          = {2026},
  eprint        = {2610.30384},
  archivePrefix = {arXiv},
  primaryClass  = {cs.LG}
}

@inproceedings{jang2024,
  author    = {Jang, Kyoungseok and Komiyama, Junpei and Yamazaki, Kazutoshi},
  title     = {Fixed Confidence Best Arm Identification in the {B}ayesian Setting},
  booktitle = {Advances in Neural Information Processing Systems},
  volume    = {37},
  pages     = {17789--17829},
  year      = {2024},
  doi       = {10.52202/079017-0566}
}

@article{kaufmann2016,
  author    = {Kaufmann, Emilie and Capp{\'e}, Olivier and Garivier, Aur{\'e}lien},
  title     = {On the Complexity of Best-Arm Identification in Multi-Armed Bandit Models},
  journal   = {Journal of Machine Learning Research},
  volume    = {17},
  number    = {1},
  pages     = {1--42},
  year      = {2016},
  url       = {https://jmlr.org/papers/v17/kaufman16a.html}
}

@article{lai1997,
  author    = {Lai, Tze Leung},
  title     = {On optimal stopping problems in sequential hypothesis testing},
  journal   = {Statistica Sinica},
  volume    = {7},
  number    = {1},
  pages     = {33--51},
  year      = {1997},
  url       = {https://www3.stat.sinica.edu.tw/statistica/oldpdf/A7n12.pdf}
}

@inproceedings{russo2026,
  author        = {Russo, Alessio and Welch, Ryan and Pacchiano, Aldo},
  title         = {In-Context Learning for Pure Exploration},
  booktitle     = {International Conference on Learning Representations},
  pages         = {14493--14509},
  year          = {2026},
  url           = {https://proceedings.iclr.cc/paper_files/paper/2026/file/18023809c155d6bbed27e443043cdebf-Paper-Conference.pdf},
  eprint        = {2506.01876},
  archivePrefix = {arXiv},
  primaryClass  = {cs.LG}
}

@misc{russo2026c,
  author        = {Russo, Alessio and Lee, Yin-Ching and Welch, Ryan and Pacchiano, Aldo},
  title         = {In-Context Pure Exploration in Continuous Decision Spaces},
  howpublished  = {arXiv:2602.17976},
  note          = {ICML 2026 Workshop on Hypothesis Testing},
  year          = {2026},
  eprint        = {2602.17976},
  archivePrefix = {arXiv},
}

@misc{hu2026,
  author        = {Hu, Xinyi and Russo, Alessio and Pacchiano, Aldo},
  title         = {{ICMAPE}: In-Context Multiagent Pure Exploration},
  howpublished  = {arXiv:2609.33986},
  year          = {2026},
  eprint        = {2609.33986},
  archivePrefix = {arXiv},
}

@article{evendar2006,
  author  = {Even-Dar, Eyal and Mannor, Shie and Mansour, Yishay},
  title   = {Action Elimination and Stopping Conditions for the Multi-Armed Bandit and Reinforcement Learning Problems},
  journal = {Journal of Machine Learning Research},
  volume  = {7},
  number  = {39},
  pages   = {1079--1105},
  year    = {2006},
  url     = {https://jmlr.org/papers/v7/evendar06a.html}
}

@inproceedings{degenne2019,
  author    = {Degenne, R{\'e}my and Koolen, Wouter M. and M{\'e}nard, Pierre},
  title     = {Non-Asymptotic Pure Exploration by Solving Games},
  booktitle = {Advances in Neural Information Processing Systems},
  volume    = {32},
  year      = {2019},
  url       = {https://proceedings.neurips.cc/paper_files/paper/2019/file/8d1de7457fa769ece8d93a13a59c8552-Paper.pdf}
}

@book{lattimore2020,
  author    = {Lattimore, Tor and Szepesv{\'a}ri, Csaba},
  title     = {Bandit Algorithms},
  publisher = {Cambridge University Press},
  year      = {2020}
}

\appendix
\section{Overview of the proof of \texorpdfstring{\cref{prop:uniform}}{Proposition 1}}\label{app:uniform}
This appendix outlines the proof of \cref{prop:uniform}, the result on uniform correctness, in two steps. Step~1 proves the lower bound, by comparing each instance with its swapped version. Step~2 proves the upper bound, with a learner whose checkpoints double, and whose averaged cost is of order $\log(1/\delta)$ under the integrability condition of the proposition.

\proofstep{1}{The lower bound}
Fix $\mu$ with a unique best arm. Let $\mu'=\pi(\mu)$ be $\mu$ with the means of its best arm and of an arm with the second-largest mean exchanged (if several arms have this mean, we take the one with the smallest index). On the set $U$ of \cref{sec:phases}, this is the swap used there. The instance $\mu'$ has a different best arm, and uniform correctness bounds the error by $\delta$ at both instances. Hence, the learner recommends the best arm of $\mu$ with probability at least $1-\delta$ under $\mu$, and with probability at most $\delta$ under $\mu'$. Since $\delta<1/2$, the second probability is the smaller one. Therefore, the transportation lemma of \citet{kaufmann2016} and the monotonicity of $\kl$ give
\[
\sum_a\E_\mu[N_a]\,d(\mu_a,\mu'_a)\geq\kl(1-\delta,\delta),
\]
where $N_a$ is the number of samples of arm $a$. Only the two exchanged arms change, and each of their divergences is at most $\Delta^2/(2v_-)$, since $d(u,v)\leq(u-v)^2/(2v_-)$. These two arms receive at most $\tau$ samples in total. Hence $\E_\mu\tau\geq2v_-\kl(1-\delta,\delta)/\Delta^2$. Finally, we integrate this bound against $H$. For every $0<g\leq d_\M$ we have $g^{-2}=d_\M^{-2}+2\int_g^{d_\M}x^{-3}\,dx$, and Tonelli's theorem then gives the identity for $\E_H\Delta^{-2}$ in~\eqref{eq:uniform}, even when both sides are infinite.

\proofstep{2}{The upper bound}
At checkpoint $j=0,1,\dots$, our learner samples every arm until it has $2^j$ observations. It stops when the empirical gap between the two largest projected means exceeds $2\epsilon_j$, where $\epsilon_j=\sqrt{2v_+a_j/2^j}$ and $a_j=\log(4K(j+1)^2/\delta)$. With this choice, all estimates are within $\epsilon_j$ of their means at every checkpoint, with probability at least $1-\delta$ (by the tail bound~\eqref{eq:tails} of \cref{app:pase} and a union bound). On this event, the empirical leader is the best arm whenever it leads by more than $2\epsilon_j$. Hence the learner is uniformly $\delta$-correct. Moreover, at an instance with gap $\Delta$, suppose that $\epsilon_j\leq\Delta/4$. Then the learner continues past checkpoint $j$ only if some estimate errs by at least $\Delta/4$, which has probability at most $2Ke^{-2^j\Delta^2/(32v_+)}$. This gives $\E_\mu\tau=O\bigl(1+v_+\Delta^{-2}[\log(1/\delta)+\log\log(e^e+d_\M/\Delta)]\bigr)$, and integrating against $H$ gives the claim.

\section{Overview of the proof of the lower bound}\label{app:lower}
This appendix gives the main steps of the proof of the error-allocation lower bound (\cref{thm:profile}), and it shows how the lower bound of the three phases (\cref{thm:phases}) follows. Steps~1 and~2 prove \cref{thm:profile}: Step~1 compares one instance with its swapped version, and Step~2 integrates this comparison against the shared mass. Step~3 solves the optimization problem of \cref{thm:profile}, and Step~4 computes the rates of its value. Finally, Step~5 gives a bound at every $\delta$, which proves the lower half of \cref{thm:phases}. We write $\bar\tau(\mu)=\E_\mu\tau$ for the expected number of samples at $\mu$, and we recall that $z^2/2$ is the larger of the two divergences $d(\mu_{(1)},\mu_{(2)})$ and $d(\mu_{(2)},\mu_{(1)})$.

\proofstep{1}{One swapped pair}
Fix $\mu\in U$, and recall that $\pi(\mu)$ is $\mu$ with the means of its top two arms swapped. The two instances differ only on these two arms. Hence one sample of either arm has a KL divergence of at most $z^2/2$ between them. Moreover, $\pi(\mu)$ has a different best arm, so the event $\{\widehat a=a^\star(\mu)\}$ has probability $1-e(\mu)$ under $\mu$ and at most $e(\pi(\mu))$ under $\pi(\mu)$. Hence, we apply the transportation lemma of \citet{kaufmann2016} to this event, and we obtain $(z^2/2)\,\bar\tau(\mu)\geq\kl(1-e(\mu),e(\pi(\mu)))$ whenever $e(\mu)+e(\pi(\mu))\leq1$. The same bound holds with $\mu$ and $\pi(\mu)$ exchanged, since the swap does not change $z$. We average the two bounds, and the joint convexity of $\kl$ gives
\begin{equation}
\frac{z^2}{2}\,\frac{\bar\tau(\mu)+\bar\tau(\pi(\mu))}{2}\ \geq\ \ell\bigl(\bar e(\mu)\bigr),\qquad
\bar e(\mu)=\min\Bigl\{\frac{e(\mu)+e(\pi(\mu))}2,\frac12\Bigr\}.
\label{eq:pair}
\end{equation}
When $e(\mu)+e(\pi(\mu))>1$, the bound~\eqref{eq:pair} holds trivially, since $\ell(1/2)=0$.

\proofstep{2}{Integration against the shared mass}
The measure $H_\wedge$ is invariant under $\pi$, and $H_\wedge\leq H_U\leq H$. Hence $\int(e(\mu)+e(\pi(\mu)))/2\,H_\wedge(d\mu)=\int e\,dH_\wedge\leq p_H\leq\delta$, and in the same way $\int(\bar\tau(\mu)+\bar\tau(\pi(\mu)))/2\,H_\wedge(d\mu)\leq\E_H\tau$. Therefore, dividing~\eqref{eq:pair} by $z^2/2$ and integrating against $H_\wedge$ gives
\begin{equation}
\E_H\tau\ \geq\ \int\frac{2\,\ell(\bar e(\mu))}{z^2}\,H_\wedge(d\mu),\qquad\text{where}\quad\int\bar e\,dH_\wedge\leq\delta.
\label{eq:integrated}
\end{equation}
Here $H_\wedge$ lives on $U$, where the swap is defined. Finally, since $\ell$ is convex, Jensen's inequality given $z$ replaces $\bar e(\mu)$ by its conditional mean $\omega(z)$, which satisfies $0\leq\omega\leq1/2$ and $\int\omega\,d\nu_H\leq\delta$. This proves~\eqref{eq:profile}.

\proofstep{3}{The optimal allocation}
We now derive the optimal allocation~\eqref{eq:allocation} with one multiplier for the error budget. Let $\chi=-\ell'$ and $\varphi=\chi^{-1}$, where
\[
\chi(p)=2\log\frac{1-p}{p}+\frac{1-2p}{p(1-p)},\qquad \ell''(p)=\frac{1}{p^2(1-p)^2}>0 .
\]
The function $\varphi$ decreases from $1/2$ at zero to zero at infinity. For a multiplier $\lambda>0$, the function $2z^{-2}\ell(\omega)+\lambda\omega$ is minimized over $[0,1/2]$ at $\omega=\varphi(\lambda z^2/2)$. As $\lambda$ grows, the total error $\int\varphi(\lambda z^2/2)\,\nu_H(dz)$ decreases continuously from $\nu_H((0,\infty))/2$ to zero. Hence, when $0<\delta<\nu_H((0,\infty))/2$, exactly one $\lambda$ meets the error budget with equality. This allocation minimizes $2z^{-2}\ell(\omega)+\lambda\omega$ at every $z$ and spends the whole budget, so it attains the infimum, and strict convexity makes it unique. With $t_\delta=\sqrt{2/\lambda}$, it is~\eqref{eq:allocation}. The two regimes of \cref{fig:allocation} follow from the expansions $\varphi(y)=1/2-y/16+O(y^3)$ and $\ell(\varphi(y))=y^2/32+O(y^4)$ close to zero, and from $\varphi(y)\sim1/y$ at infinity. When $\delta\geq\nu_H((0,\infty))/2$, the bound is zero.

\proofstep{4}{The rates of the bound}
Assume that $\nu_H((0,x])\sim C_zx^\alpha$ as $x\to0$. Then an integration by parts and the change of variables $z=t_\delta u$ give the asymptotics of the bound. For $0<\alpha<2$, the error budget gives $\delta\sim\alpha C_zI_{\alpha-1}t_\delta^\alpha$, where $I_b=\int_0^\infty u^b\varphi(u^2)\,du$, and
\[
\mathcal L_H(\delta)\sim c_\alpha C_z^{2/\alpha}\delta^{1-2/\alpha},\qquad c_\alpha=\frac{2\alpha}{2-\alpha}(\alpha I_{\alpha-1})^{2/\alpha}.
\]
Here we use $\int_0^\infty u^{\alpha-3}\ell(\varphi(u^2))\,du=\alpha I_{\alpha-1}/(2-\alpha)$, which follows by integrating by parts twice, since $\ell'(\varphi(y))=-y$.
For $\alpha=2$, the error budget gives $\delta\sim2C_zt_\delta^2\log(1/t_\delta)$, and $\mathcal L_H(\delta)\sim C_z\log^2(1/\delta)$. If $M_H=2\int z^{-2}\nu_H(dz)$ is finite, then $\mathcal L_H(\delta)\sim M_H\log(1/\delta)$. For the running example, $\beta=1$ gives $C_z=3\sigma^2$, and $\beta=2$ gives $M_H=12\sigma^2$.

\proofstep{5}{A bound at every $\delta$}
The rates above require $\nu_H((0,x])\sim C_zx^\alpha$, while the three phases (\cref{thm:phases}) only ask for the inequality $F_\wedge(x)\geq c_0x^\alpha$. Hence we also need a bound that uses this inequality directly. For $0\leq p\leq1/2$, the Bretagnolle--Huber inequality for two Bernoulli laws \citep[Ch.~14]{lattimore2020} gives $e^{-\ell(p)}\leq4p$. Hence, writing $s=\ell(p)$ and minimizing $s/g^2+e^{-s}/x^2$ over $s\geq0$, we obtain, for all $g,x>0$,
\[
\frac{\ell(p)}{g^2}+\frac{4p}{x^2}\ \geq\ k_x(g)=
\begin{cases}
x^{-2}, & g\leq x,\\
[1+2\log(g/x)]/g^2, & g>x.
\end{cases}
\]
We use this bound with $p=\bar e(\mu)$ and $g=\Delta$ in~\eqref{eq:integrated}, together with $z^2\leq\Delta^2/v_-$, which follows from $d(u,v)\leq(u-v)^2/(2v_-)$. This gives $\E_H\tau\geq2v_-\bigl[\int k_x(\Delta)\,dH_\wedge-4\delta/x^2\bigr]$. Since $k_x(g)=4\int_{\max(x,g)}^\infty t^{-3}\log(t/x)\,dt$, Tonelli's theorem then gives, for every $x>0$,
\begin{equation}
\NH(\delta)\ \geq\ 8v_-\Bigl[\int_x^\infty\frac{F_\wedge(t)}{t^3}\log\frac tx\,dt-\frac{\delta}{x^2}\Bigr]_+ .
\label{low-eq-explicit}
\end{equation}
The bound~\eqref{low-eq-explicit} holds for every $x>0$, so we choose $x$ to make it large. If $F_\wedge(t)\geq c_0t^\alpha$ for small $t$, the integral is at least of order $x^{\alpha-2}$ for $\alpha<2$, $\log^2(1/x)$ for $\alpha=2$ and $\log(1/x)$ for $\alpha>2$. Hence, the choices $x\propto\delta^{1/\alpha}$ for $\alpha<2$ (with a large enough constant) and $x=\sqrt\delta$ for $\alpha\geq2$ give the lower rates $\delta^{1-2/\alpha}$, $\log^2(1/\delta)$ and $\log(1/\delta)$. Together with the upper bound (\cref{thm:pase}), this proves the three phases (\cref{thm:phases}).

\section{Overview of the proof of \texorpdfstring{\cref{thm:pase}}{Theorem 4}}\label{app:pase}
This appendix outlines the proofs of the upper bound (\cref{thm:pase}) and of the pairwise bound $p_H\leq P_2\leq P$, in five steps. Step~1 gives two tools. Step~2 bounds the prior error by $P$, and Step~3 uses this bound to control the budget, which proves part~(i). Step~4 bounds the cost, which proves part~(ii). Finally, Step~5 proves the pairwise bound. For $j\neq a^\star$, we write $\Delta_j=\mu_{a^\star}-\mu_j\geq\Delta$, and $t_k=b_k\sqrt{2v_+/n_k}$. By~\eqref{eq:test}, a checkpoint $k<m$ removes arm $i$ when $\widehat g_{\widehat a}(n_k)-\widehat g_i(n_k)\geq t_k$, and at the budget PCE returns the empirical leader.

\proofstep{1}{Two tools}
First, let $\widehat g(n)$ be the projected mean of $n$ observations of an arm with mean $\mu_0$. Then the Chernoff bound for exponential families \citep{cappe2013} and $d(u,v)\geq(u-v)^2/(2v_+)$ give
\begin{equation}
\Pp_{\mu_0}(\widehat g(n)-\mu_0\geq u)\vee\Pp_{\mu_0}(\mu_0-\widehat g(n)\geq u)\leq e^{-nu^2/(2v_+)},\qquad u>0.
\label{eq:tails}
\end{equation}
For Gaussian rewards the same bound holds for the raw means. Secondly, the envelope and Tonelli's theorem give a bound on the prior mass of the small gaps:
\begin{equation}
\Lambda_H(a)=\E_He^{-a\Delta^2}=\int_0^\infty2ax\,e^{-ax^2}F(x)\,dx\leq C\,\Gamma(1+\alpha/2)\,a^{-\alpha/2},\qquad a>0.
\label{eq:Lambda}
\end{equation}

\proofstep{2}{One test and the prior error}
Checkpoint $k$ removes the best arm only if some arm $j$ is at least $t_k$ ahead of it. For a fixed $j$, if $\widehat g_j(n_k)-\widehat g_{a^\star}(n_k)\geq t_k$, one of the two estimation errors is at least $(t_k+\Delta_j)/2$. Since $(t_k+\Delta_j)^2\geq t_k^2+\Delta^2$ and $n_kt_k^2/(8v_+)=b_k^2/4$, the bound~\eqref{eq:tails} gives this event a probability of at most $2(n_k/\bar n)^\gamma e^{-n_k\Delta^2/(8v_+)}$, with $\gamma=c/4$. For Gaussian rewards, the exact tail of the difference of the means gives $\gamma=c/2$. This also holds for projected means, since the projection on $\M$ keeps the order of the means and does not increase their differences. If the best arm is never removed, an error needs an arm $j$ with $\widehat g_j(\bar n)\geq\widehat g_{a^\star}(\bar n)$. This needs an estimation error of at least $\Delta_j/2$, which has probability at most $2e^{-\bar n\Delta^2/(8v_+)}$ by~\eqref{eq:tails}. A union bound and~\eqref{eq:Lambda} then give $p_H(\bar n)\leq P(\bar n)$. The counts $n_k<\bar n$ are distinct integers $\lceil r^l\rceil$, so a geometric series bounds the sum in~\eqref{eq:explicit}. Hence $P(\bar n)\leq A_1C\bar n^{-\alpha/2}$ when $\gamma>\alpha/2$, where $A_1$ depends only on $K$, $v_+$, $\alpha$, $\gamma$ and $r$. In the other cases, $\gamma\leq\alpha/2$, each term in the brackets of~\eqref{eq:explicit} is at most $\bar n^{-\gamma}$, so $P(\bar n)\leq A_1'C\log(e\bar n)\,\bar n^{-\gamma}$ for another such constant $A_1'$.

\proofstep{3}{The budget}
We now prove part~(i) and bound the budget. Since $P(n)\to0$, some grid point $n$ has $\bar p(n)\leq P(n)\leq\delta$, so the budget $\bar n_\delta$ that PCE selects exists. Moreover, $p_H(\bar n_\delta)\leq\bar p(\bar n_\delta)\leq\delta$, which is part~(i). For part~(ii), let $\bar n_P$ be the smallest point of $\mathcal G$ with $P(\bar n_P)\leq\delta$. Since $\bar p\leq P$, the point $\bar n_P$ is feasible for the search, so $\bar n_\delta\leq\bar n_P$. This comparison needs no monotonicity of the error in the budget. When $\gamma>\alpha/2$, we have $\bar n_P\leq2\rho(A_1C/\delta)^{2/\alpha}$ for small $\delta$, and otherwise $\bar n_P$ is at most polynomial in $1/\delta$.

\proofstep{4}{The cost}
We now bound the averaged number of samples $\E_H\tau$. At a fixed budget $\bar n$, let $\tilde n(x)=(8v_+c/x^2)(1+\log^+(\bar nx^2/(8v_+c)))$, where $\log^+y=\max\{\log y,0\}$. A checkpoint with $n_k\geq\tilde n(\Delta_j)$ has $t_k\leq\Delta_j/2$. Hence, while the best arm is active, this checkpoint removes arm $j$ unless an estimation error is at least $\Delta_j/4$. By~\eqref{eq:tails}, arm $j$ survives such a checkpoint with probability at most $2e^{-n_k\Delta_j^2/(32v_+)}$. Each survival costs the next batch of samples, and summing these costs over the geometric counts gives
\[
\E_\mu\tau\leq K\min\{\bar n,T_{\bar n}(\Delta)\}+K\bar n\,w(\mu)\,\1\{K\geq3\},\qquad T_{\bar n}(x)=A_2\,\frac{1+\log^+(\bar nx^2)}{x^2},
\]
where $A_2$ depends only on $K,v_+,c,r,d_\M$, and $w(\mu)$ is the probability that the best arm is removed (hence $w\leq e$, since such a removal causes an error). After such a removal the run can last until the budget. With two arms, a removal ends the run, so the last term is absent. Next, the function $x\mapsto\min\{\bar n,T_{\bar n}(x)\}$ is nonincreasing, and it equals $\bar n$ for $x<\sqrt{A_2/\bar n}$. Hence Tonelli's theorem and $H(\Delta<x)\leq Cx^\alpha$ give
\[
\mathcal T(\bar n)=\E_H\min\{\bar n,T_{\bar n}(\Delta)\}\leq T_{\bar n}(d_\M)+2A_2C\int_{\min\{d_\M,\sqrt{A_2/\bar n}\}}^{d_\M}x^{\alpha-3}\bigl(1+\log^+(\bar nx^2)\bigr)\,dx.
\]
As in~\eqref{eq:phases}, the right side is at most a constant times $C\bar n^{1-\alpha/2}$, $C\log^2(e\bar n)$ and $C\log(e\bar n)$ in the three phases. We combine three facts: $\mathcal T$ is nondecreasing, $\bar n_\delta\leq\bar n_P$, and $\E_Hw\leq p_H(\bar n_\delta)\leq\delta$. Hence $\E_H\tau\leq K\mathcal T(\bar n_P)+K\bar n_P\delta\,\1\{K\geq3\}$. For $\alpha<2$ and $\gamma>\alpha/2$, both terms are at most a constant times $C^{2/\alpha}\delta^{1-2/\alpha}$. For $\alpha\geq2$, $\log\bar n_P$ is at most of order $\log(1/\delta)$, so the first term has the order $r_\alpha(\delta)$. Moreover, with $\gamma\geq1$ each of the $O(\log\bar n)$ terms in the brackets of~\eqref{eq:explicit} is at most $1/\bar n$, so $\bar n_P\delta$ is at most of order $\log(1/\delta)$. This proves part~(ii).

\proofstep{5}{The pairwise bound}
For $j\neq a^\star$, the pair run $\Pi_j$ is PCE run on the arms $a^\star$ and $j$ alone, with the same rewards and its own random tie-break. Its error $e_2(\mu,j)$ is the probability that it returns $j$. We fix the rewards. If $a^\star$ and $j$ both survive checkpoint $k$, both are less than $t_k$ behind the leader, so $|\widehat g_{a^\star}(n_k)-\widehat g_j(n_k)|<t_k$, and $\Pi_j$ does not stop at checkpoint $k$. Hence, if the algorithm removes $a^\star$ at checkpoint $k$, the pair run of the leader $j$ has not stopped before $k$, and it returns $j$, which is at least $t_k$ ahead of $a^\star$. Otherwise, the algorithm can err only at the budget. Let $\mathcal I$ be the set of active arms with the largest estimate there. Then $\Pi_j$ reaches the budget for every $j\in\mathcal I\setminus\{a^\star\}$. If $a^\star\notin\mathcal I$, each of these pair runs errs. If $a^\star\in\mathcal I$, each of them ends in a tie and errs with probability $1/2$. Since the algorithm breaks the tie uniformly at random, it errs with probability $1-1/|\mathcal I|$. This is at most $(|\mathcal I|-1)/2$, the sum of the errors of these pair runs. Hence $e(\mu)\leq\sum_{j\neq a^\star}e_2(\mu,j)$, and $p_H\leq P_2$.

Moreover, $\Pi_j$ returns $j$ only if $\widehat g_j(n_k)-\widehat g_{a^\star}(n_k)\geq t_k$ at some $k<m$ or $\widehat g_j(\bar n)\geq\widehat g_{a^\star}(\bar n)$, so the bounds on these events give $P_2\leq P$. Finally, for Gaussian rewards with a common variance and raw means, $\Pi_j$ uses only the differences of the rewards of the two arms, whose law depends only on $\Delta_j$. Hence $e_2(\mu,j)=\bar e_2(\Delta_j)$, which gives the formula for $P_2$ in \cref{sec:budget}.
\end{document}